\pdfoutput=1
\documentclass[10pt,twocolumn,letterpaper]{article}

\PassOptionsToPackage{table}{xcolor}
\usepackage[pagenumbers]{cvpr}

\usepackage{pifont}
\usepackage{amsmath}
\usepackage{amssymb}
\usepackage{amsthm}
\usepackage{xcolor}
\usepackage{caption}
\usepackage{multirow}
\usepackage{xspace}
\usepackage{bm}
\usepackage{microtype}
\usepackage{booktabs}

\newtheorem{theorem}{Theorem}

\newtheorem{proposition}{Proposition}

\theoremstyle{remark}

\definecolor{mygray}{gray}{.9}

\newcommand{\method}{\ensuremath{\sigma}\textnormal{-Shift}\xspace}
\newcommand{\dflow}{\ensuremath{\Delta}\textnormal{-Flow}\xspace}
\newcommand{\para}[1]{\par\noindent\textbf{#1}}

\definecolor{cvprblue}{rgb}{0.21,0.49,0.74}
\usepackage[pagebackref,breaklinks,colorlinks,allcolors=cvprblue]{hyperref}

\def\confName{CVPR}
\def\confYear{2027}

\title{$\sigma$-Shift: Rethinking Flow Initialization for One-Step Action Generation in World-Action Models}

\author{
Lin Li$^{1,3}$, Song Jin$^{2}$, Long Chen$^{1,*}$, Haochen Shi$^{3,4}$, Jiaming Lei$^{2}$, \\
Jiahui Li$^{2}$, Songchen Ma$^{1,3}$, Jun Xiao$^{2}$, Kwang-Ting Cheng$^{1,3,*}$ \\[4pt]
{\normalsize $^{1}$The Hong Kong University of Science and Technology \quad $^{2}$Zhejiang University} \\
{\normalsize $^{3}$ACCESS -- AI Chip Center for Emerging Smart Systems \quad $^{4}$Hong Kong Polytechnic University}
}

\begin{document}
\maketitle
{\renewcommand\thefootnote{}\footnotetext{$^{*}$Corresponding authors.}}
\begin{abstract}

Recent flow-based world-action models (WAMs) couple predictive visual representations with flow-matching action experts for robotic manipulation.  Nevertheless, their iterative action generation demands multiple forward passes, causing high latency.
To reduce this cost, existing approaches explore training-based or training-free one-step generation, with the latter adopting Gaussian or history-informed sources but still querying the frozen action expert at the full-noise endpoint.
This shared endpoint suffers from \textbf{Terminal Singularity}: effective supervision vanishes toward the endpoint in the evaluated WAMs, while the ideal Gaussian one-step mapping becomes independent of its initial source.
To this end, we propose \textbf{$\sigma$-Shift}, a training-free framework that shifts one-step prediction to interior noise levels, where effective supervision remains non-vanishing and the ideal flow retains source dependence. Specifically, $\sigma$-Shift constructs an action-structured prior through arm motion extrapolation and an equal-likelihood gripper center, mitigating temporal lag and no-transition bias in reused actions. It then evaluates the prior at two interior levels and selects between the resulting candidates using a noise-aware trust criterion. Without extra training, $\sigma$-Shift serves as a plug-and-play inference module for existing WAMs.
Extensive experiments on simulated and real-world manipulation tasks demonstrate the effectiveness and efficiency of $\sigma$-Shift.
\end{abstract}
\vspace{-1em}

\section{Introduction}
\label{sec:intro}

World-action models (WAMs)~\cite{hu2025vpp,li2025uva,yuan2026fastwam,zhang2026imagewam,li2026causal,ye2026world} have emerged as a promising paradigm for robotic manipulation by jointly modeling future visual dynamics and robot actions. Recent WAMs (\eg, FastWAM~\cite{yuan2026fastwam} and ImageWAM~\cite{zhang2026imagewam}) leverage pretrained video or image generative models~\cite{wan2025wan,labs2025flux} to learn visual representations, which condition a flow-matching action expert~\cite{lipman2023flow,liu2023rectified} to generate future action chunks. Such an action expert learns a velocity field that progressively transports Gaussian noise toward the target action distribution via iterative integration. 
Despite their strong performance, flow-based action generation typically involves multiple forward passes through the action expert, causing substantial inference latency~\cite{su2026onestepwam,lv2026realtimewam}. This computational overhead can limit the frequency of closed-loop replanning and delay timely responses to environmental changes, challenging real-time robotic manipulation.

\begin{figure}
    \centering
    \includegraphics[width=1\linewidth]{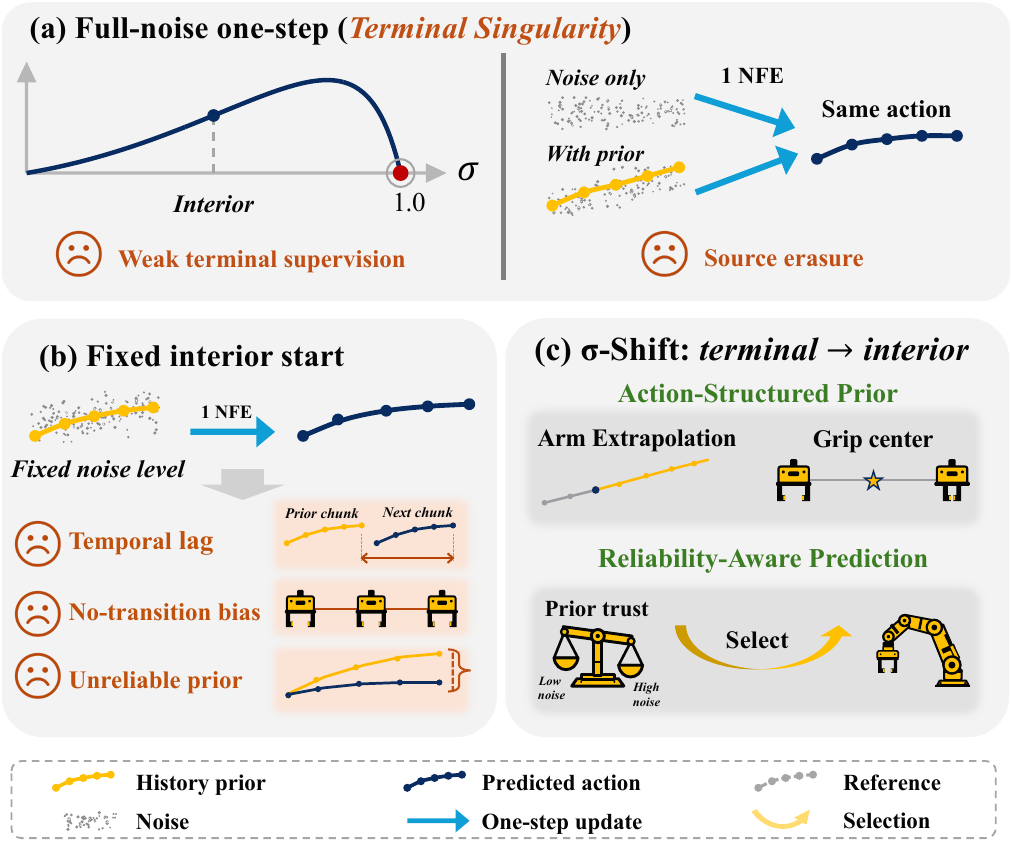}
    \vspace{-1.5em}
    \caption{\textbf{Rethinking the starting noise level.}
\textbf{(a)} We reveal two aspects of \emph{Terminal Singularity}: vanishing effective supervision in the WAMs and source erasure under the ideal Gaussian flow.
\textbf{(b)} Fixed interior start preserves source information but still struggles with temporal lag, no-transition bias, and unreliable action priors.
\textbf{(c)} Our $\sigma$-Shift constructs an action-structured prior and adaptively selects between two interior levels based on prior reliability.}
    \label{fig:intro}
\vspace{-0.5em}
\end{figure}

To alleviate this bottleneck, recent studies have explored efficient flow-based action generation via few-step or even one-step sampling. One line of research reduces the number of sampling steps through adaptive integration~\cite{hu2024adaflow}, consistency-based learning~\cite{zhang2024flowpolicy,lv2026realtimewam}, trajectory distillation~\cite{wang2026anystepwam,zhang2026oswam}, or velocity calibration~\cite{su2026onestepwam}. Another line of research exploits temporal continuity to construct more informative flow sources. For instance, A2A~\cite{jia2026a2a} and FLASH~\cite{bai2026flash} leverage historical actions to facilitate efficient generation, while $\Delta$-Flow~\cite{zuo2026deltaflow} extends history-informed transport to robot foundation models and further demonstrates its training-free adaptation to pretrained WAMs. These studies have advanced efficient action generation from both sampling and source perspectives. Despite these technological strides, we still observe a common assumption underlying training-free one-step generation: \textit{the frozen action expert is queried at the terminal noise level, regardless of how the flow source is constructed}. As illustrated in Fig.~\ref{fig:intro}a, Gaussian one-step sampling and training-free $\Delta$-Flow adopt different action sources, but both evaluate the pretrained velocity field at $\sigma=1$. Our analysis reveals a phenomenon termed \textbf{Terminal Singularity}, which manifests in two distinct aspects. \textbf{First}, although high-noise levels are frequently sampled during training, their effective supervision vanishes towards the full-noise endpoint in the evaluated WAMs, leaving the learned velocity field less tightly constrained. \textbf{Second}, the ideal one-step mapping of a Gaussian-trained flow becomes independent of its initial source at $\sigma=1$, removing any principled dependence of the ideal terminal prediction on a history-informed source.

Motivated by these observations, we introduce \textbf{$\sigma$-Shift}, a training-free framework that rethinks flow initialization for one-step action generation in frozen WAMs. Rather than modifying the pretrained velocity field, we \textit{shift one-step prediction from the terminal endpoint to interior noise levels}, where effective training supervision remains non-vanishing in the evaluated WAMs and the ideal Gaussian flow retains its dependence on the source. Inspired by the temporal continuity exploited in prior works~\cite{jia2026a2a,bai2026flash,zuo2026deltaflow}, we further leverage historical actions as informative priors for interior initialization. Nevertheless, directly reusing historical actions at a fixed interior noise level raises two key questions (\cf~Fig.~\ref{fig:intro}b): \ding{182} \textit{How can historical actions be transformed into informative flow sources?} Simply reusing previous commands may introduce temporal lag in arm motion, while propagating gripper states may favor holding over transitions, leading to a no-transition bias. \ding{183} \textit{To what extent should interior initialization rely on historical actions?} Even a carefully constructed action prior may become unreliable during execution. A fixed interior noise level cannot accommodate such variations, potentially introducing prediction bias, while adaptive selection should not incur additional sequential evaluations of the frozen action expert.

To answer \ding{182}, we devise an \textbf{action-structured prior construction} that accounts for the distinct temporal characteristics of arm and gripper commands. Although historical actions provide informative motion cues, directly reusing them may introduce temporal lag, as the robot continues moving during action execution. To alleviate this issue, we employ \textit{arm motion extrapolation} to extend the recent motion trend towards the forthcoming action sequence. 
By contrast, Gripper commands exhibit prolonged holding states interspersed with discrete transitions, making continuous extrapolation less suitable. 
To account for such discrete behaviors, we introduce an \textit{equal-likelihood gripper center} that is equidistant from candidate holding and transition trajectories in normalized action space. Under isotropic Gaussian corruption, these hypotheses have equal likelihoods at the center, alleviating the initialization bias towards state persistence. The arm prior and gripper center are then incorporated into the interior flow source through \textit{noise-masked interpolation}, allowing the frozen action expert to refine the initialization based on current visual observations.

Nevertheless, an informative action prior is not necessarily a reliable one. A lower starting noise level strengthens the impact of historical information, but also amplifies the effect of prior mismatch when previous commands fail to predict forthcoming actions. In contrast, a higher noise level suppresses this mismatch at the expense of weaker prior guidance. To accommodate this trade-off (\ding{183}), we develop \textbf{reliability-aware one-step prediction} that evaluates the same action prior at two interior noise levels. The higher-noise prediction offers a less prior-dependent reference for a \textit{noise-aware trust criterion}, which assesses the discrepancy between historical information and predicted actions. We retain the lower-noise prediction when estimated discrepancy is sufficiently small, and otherwise select the higher-noise candidate. Both predictions are computed in one batched forward pass, so adaptive selection adds no integration step.

For a thorough evaluation~\cite{li2024survey}, we evaluate $\sigma$-Shift on both simulated and real-world manipulations. It consistently demonstrates strong performance across benchmarks, achieving average SRs of \textbf{90.7\%} and \textbf{92.2\%} on RoboTwin~2.0~\cite{chen2025robotwin2} with FastWAM and ImageWAM, respectively, while delivering \textbf{$4.5\times$} and \textbf{$1.8\times$} policy-call speedups over their official multi-step samplers. For LIBERO-Plus subset~\cite{fei2025liberoplus}, $\sigma$-Shift obtains \textbf{84.1\%} SR, compared with 82.1\% for Gaussian-10 and 82.8\% for \dflow-1. Though interior initialization closes most of the substantial gap between 1-Step and the multi-step sampler starting from this strong initialization, the action-structured prior and adaptive selection further improve robustness under Randomized scenes.  Furthermore, on three precision-sensitive real-world tasks with LingBot-VA~\cite{li2026causal}, $\sigma$-Shift performs comparably to the official ten-step sampler, demonstrating the practicality of training-free one-step acceleration for real-world manipulation.

\section{Related Work}

\paragraph{World-Action Models (WAMs).}
World-action models (WAMs) integrate predictive visual dynamics into robotic manipulation and generally comprise three lines of work:
\textbf{Predictive visual representations}~\cite{du2023unipi,hu2025vpp,tian2024seer}, which guide policy learning via future visual features;
\textbf{Joint video-action modeling}~\cite{li2025uva,li2026causal,ye2026world}, which unifies visual dynamics and action generation; and
\textbf{Efficient visual modeling}~\cite{yuan2026fastwam,zhang2026imagewam}, which reduces computational overhead by bypassing explicit video generation (\eg, FastWAM) or using lightweight image editing (\eg, ImageWAM). Despite these advances, most WAMs rely on iterative flow-based action generation, incurring high inference latency that hinders real-time control.

\vspace{-0.5em}
\paragraph{One-Step Generation.}
Existing flow-based action acceleration methods fall into three main categories:
1) \textbf{Adaptive sampling}~\cite{hu2024adaflow,chen2025densejump}, which reduces integration steps via dynamic intervals or non-uniform schedules;
2) \textbf{One-step learning}~\cite{zhang2024flowpolicy,prasad2024consistencypolicy,li2026onestepflowpolicy,dong2026flow2one}, which uses consistency learning or distillation for few-step prediction, recently extended to WAMs via velocity calibration~\cite{su2026onestepwam}, asynchronous generation~\cite{lv2026realtimewam}, and distillation~\cite{wang2026anystepwam}; and
3) \textbf{History-informed generation}~\cite{jia2026a2a,bai2026flash,zuo2026deltaflow}, which constructs informative flow sources from past actions. Notably, $\Delta$-Flow~\cite{zuo2026deltaflow} enables training-free WAM adaptation via history-based source replacement. However, they still query the frozen velocity field at the full-noise endpoint, ignoring noise-dependent supervision. In contrast, $\sigma$-Shift evaluates history-based sources at better-supervised interior noise levels and modulates their influence by prior reliability without retraining.

\vspace{-0.5em}
\paragraph{Flow Initialization.}
Informative starting states have been studied in both generative modeling and robotics. SDEdit~\mbox{\cite{meng2022sdedit}} denoises a noised guide image; PriorGrad~\mbox{\cite{lee2022priorgrad}} and BRIDGeR~\mbox{\cite{chen2024bridger}} learn informative sources; Streaming Diffusion Policy~\mbox{\cite{hoeg2024streaming}} and real-time chunking~\mbox{\cite{black2025rtc}} reuse partially denoised or committed actions; and Lin \etal~\mbox{\cite{lin2024flawed}} retrain diffusion models with a zero-terminal-SNR schedule to remove a terminal training--inference mismatch. These methods target editing, learned transport, or continuous execution, mostly with retraining. In this paper, we study one-step initialization of frozen WAMs, whose full-noise endpoint is reached but receives zero training weight, and construct the source from action structure and prior reliability.

\section{Method}
\label{sec:method}

We first formulate one-step action generation in frozen WAMs and identify two key factors affecting effectiveness (\S\ref{sec:flow_formulation}), followed by an analysis of one-step feasibility and \textbf{Terminal Singularity} (\S\ref{sec:terminal_analysis}). We then present \textbf{$\sigma$-Shift}, which combines interior initialization with reliability-aware use of action history for training-free inference (\S\ref{sec:sigma_shift}).

\begin{figure*}[t]
\centering
\includegraphics[width=\linewidth]{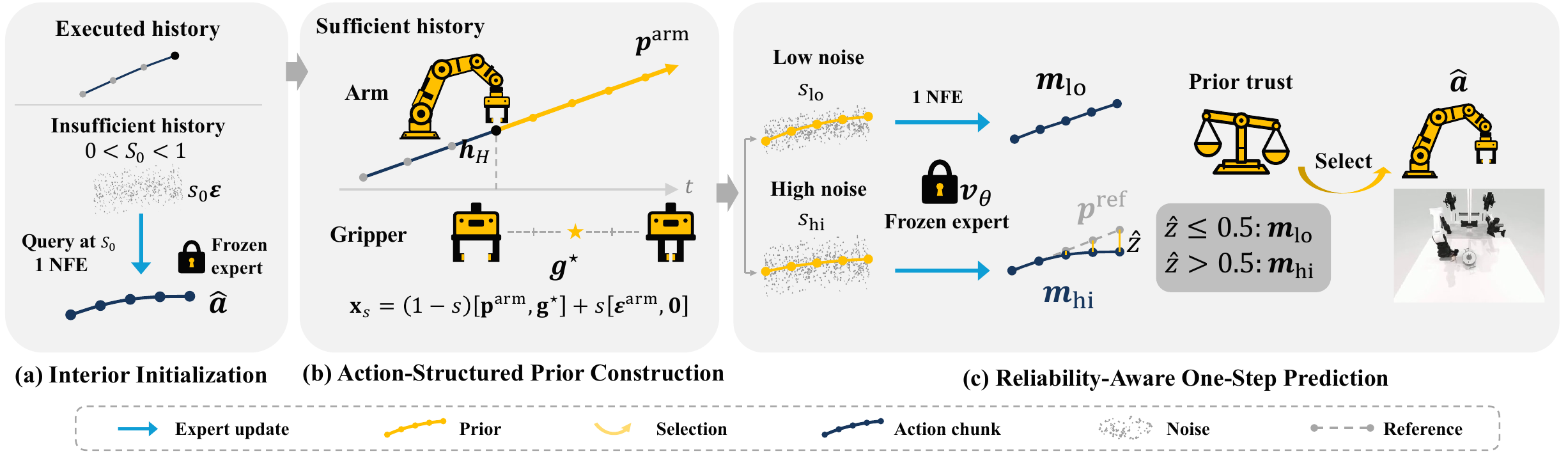}
\vspace{-1.5em}
\caption{\textbf{Overview of $\sigma$-Shift.} \textbf{(a) Interior initialization.} When action history is insufficient, one-step prediction starts from scaled Gaussian noise at an interior level. \textbf{(b) Action-structured prior construction.} With sufficient history, arm motion extrapolation and an equal-likelihood gripper center provide a noise-masked source for interior initialization. \textbf{(c) Reliability-aware one-step prediction.} The frozen action expert generates two candidates at different interior noise levels in a single batched forward pass. A noise-aware trust criterion evaluates prior reliability using the high-noise prediction and a history-based reference, selecting the final action chunk.}
\vspace{-0.5em}
\label{fig:method}
\end{figure*}

\subsection{Preliminaries}
\label{sec:flow_formulation}

\paragraph{Conditional action flow.} 
Given visual observations, user instructions, and proprioception, a pretrained WAM~\cite{yuan2026fastwam,zhang2026imagewam} predicts an action chunk $\bm A\in\mathbb{R}^{H\times d_{\mathrm{act}}}$.\footnote{WAMs may also predict future visual observations (\eg, images or videos). Since our focus is on one-step action generation, we omit the visual prediction branch for simplicity.}
Let $\bm a\in\mathbb{R}^d$ denote its normalized, flattened representation, with $d=Hd_{\mathrm{act}}$, and $c$ the conditioning context. Following flow matching~\cite{lipman2023flow,liu2023rectified}, the action expert $\bm v_\theta(\bm x,\sigma,c)$ learns a velocity field along the interpolation between target actions and Gaussian noise, $\bm x_\sigma=(1-\sigma)\bm a+\sigma\bm\epsilon$ with $\bm\epsilon\sim\mathcal{N}(\bm 0,\bm I_d)$ and $\sigma\in[0,1]$,
where $\sigma=0$ and $1$ correspond to the action and noise endpoints, respectively. The action expert is trained to predict the target velocity $\bm u=\bm\epsilon-\bm a$ by minimizing:
\begingroup
\setlength{\abovedisplayskip}{4pt}
\setlength{\belowdisplayskip}{4pt}
\setlength{\abovedisplayshortskip}{4pt}
\setlength{\belowdisplayshortskip}{4pt}
\begin{equation}
\label{eq:action_flow_loss}
\mathcal{L}(\bm v_\theta)=\int_0^1q(\sigma)\,\mathbb{E}\|\bm v_\theta(\bm x_\sigma,\sigma,c)-\bm u\|_2^2\,\mathrm{d}\sigma.
\end{equation}
\endgroup
Here, the effective supervision $q(\sigma)=w(\sigma)\rho(\sigma)$ combines the noise-level sampling density $\rho$ and the loss weight $w$. 
During inference, a multi-step Euler solver integrates the flow from $\sigma=1$ to $0$ through repeated evaluations of $\bm v_\theta$.

\paragraph{One-step approximation.} To avoid iterative integration, we define the one-step action estimator via a single Euler update from state $\bm x$ at noise level $s\in(0,1]$, $\bm m_\theta(\bm x,s,c)=\bm x-s\bm v_\theta(\bm x,s,c)$.
As mentioned in \S\ref{sec:intro}, both Gaussian one-step sampling~\cite{luan2026snapflow,akbari2026flashwam,su2026onestepwam} and history-initialized one-step methods~\cite{zuo2026deltaflow} evaluate $\bm v_\theta$ at the terminal noise level $s=1$, albeit from different sources. To examine how initialization and noise level affect one-step prediction, we define the ideal velocity field as $\bm v^\star(\bm x,s,c)=\mathbb{E}[\bm u\mid\bm x_s=\bm x,c]$ and the corresponding conditional action estimator as $D(\bm x,s,c)=\mathbb{E}[\bm a\mid\bm x_s=\bm x,c]$. Since $\bm v^\star(\bm x,s,c)=[\bm x-D(\bm x,s,c)]/s$, the one-step prediction can be decomposed as
\begingroup
\setlength{\abovedisplayskip}{4pt}
\setlength{\belowdisplayskip}{4pt}
\setlength{\abovedisplayshortskip}{4pt}
\setlength{\belowdisplayshortskip}{4pt}
\begin{equation}
\label{eq:onestep_decomp}
\bm m_\theta(\bm x,s,c)=D(\bm x,s,c)-s\bigl(\bm v_\theta-\bm v^\star\bigr)(\bm x,s,c).
\end{equation}
\endgroup
As such, one-step accuracy depends on both the quality of the initialization-dependent estimate $D$ and the approximation error of $\bm v_\theta$. Next we analyze these two factors.

\subsection{Terminal Singularity Analysis}
\label{sec:terminal_analysis}

\paragraph{One-step feasibility.} We first consider the ideal estimator $D$, leaving aside approximation errors in $\bm v_\theta$. Suppose the conditional action distribution satisfies $p(\bm a\mid c)\propto\exp[-V(\bm a)]$ and $\nabla^2V(\bm a)\succeq\delta^{-2}\bm I_d$ for some $\delta>0$~\cite{brascamp1976extensions,saumard2014logconcavity}. Given a matched training state $\bm x_s=(1-s)\bm a+s\bm\epsilon$ and a prior-initialized state $\bm x=(1-s)\bm p+s\bm\epsilon$ with shared Gaussian noise, the ideal estimator satisfies:
\begingroup
\setlength{\abovedisplayskip}{4pt}
\setlength{\belowdisplayskip}{4pt}
\setlength{\abovedisplayshortskip}{4pt}
\setlength{\belowdisplayshortskip}{4pt}
\begin{equation}
\label{eq:source_mismatch_bound}
\begin{aligned}
\mathbb{E}\!\left[\|D(\bm x_s,s,c)-\bm a\|_2^2\mid c\right]&\leq \frac{d}{\lambda_s}\leq d\delta^2,\\
\|D(\bm x,s,c)-D(\bm x_s,s,c)\|_2&\leq\frac{(1-s)^2}{s^2\lambda_s}\|\bm p-\bm a\|_2,
\end{aligned}
\end{equation}
\endgroup
where $\lambda_s=\delta^{-2}+(1-s)^2/s^2$. The first bound characterizes the reconstruction error of $D$, while the second quantifies its sensitivity to prior mismatch. Lowering $s$ tightens the first bound but increases the sensitivity factor $(1-s)^2/(s^2\lambda_s)\in[0,1)$, which vanishes at $s=1$ (\cf~Proposition~\ref{prop:source_erasure}). These bounds assume a concentrated, unimodal $p(\bm a\mid c)$ and a bounded prior mismatch. Under this assumption, the source-free terminal estimate $\mathbb{E}[\bm a\mid c]$ is already accurate; the role of an interior query is thus to keep one-step estimation feasible while restoring source dependence, not to always improve accuracy. Source dependence matters most when $p(\bm a\mid c)$ is multimodal (\eg, gripper timing), which lies outside this assumption and is addressed empirically in \S\ref{sec:action_prior}. See the \textbf{Appendix~\S B.1} for the complete proof.

\paragraph{Terminal supervision decay.} We next examine the effective supervision $q(\sigma)=w(\sigma)\rho(\sigma)$ in Eq.~\eqref{eq:action_flow_loss}. For the evaluated FastWAM and ImageWAM~\cite{yuan2026fastwam,zhang2026imagewam}, the sampling density increases towards $\sigma=1$, whereas the loss weight vanishes at this endpoint. Combining these terms yields
\begingroup
\setlength{\abovedisplayskip}{4pt}
\setlength{\belowdisplayskip}{4pt}
\setlength{\abovedisplayshortskip}{4pt}
\setlength{\belowdisplayshortskip}{4pt}
\begin{equation}
\label{eq:terminal_density}
q(1)=0,\qquad q(\sigma)=\kappa(1-\sigma)+\mathcal{O}\bigl((1-\sigma)^2\bigr),
\end{equation}
\endgroup
as $\sigma\to1^{-}$, for some $\kappa>0$. As seen in Fig.~\ref{fig:intro}a, the effective supervision decreases towards the terminal endpoint despite frequent high-noise sampling. Moreover, since $U\sim\mathrm{Unif}[0,1)$ never yields $\sigma=1$ and $w(1)=0$, the endpoint has zero $q$-measure: the training loss is unchanged if $\bm v_\theta$ is altered at $\sigma=1$, so the network's behavior there is an extrapolation of its timestep conditioning.  This vanishing supervision constitutes the first aspect of terminal singularity, with detailed derivations provided in the \textbf{Appendix \S B.2}. Nevertheless, vanishing supervision does not necessarily imply inaccurate velocity predictions. Therefore, we examine its implications for estimation error.

\paragraph{Interior versus terminal error control.} Let $e(\sigma)=\mathbb{E}\|\bm v_\theta(\bm x_\sigma,\sigma,c)-\bm v^\star(\bm x_\sigma,\sigma,c)\|_2^2$ denote the velocity estimation error, and $\Delta=\mathcal{L}(\bm v_\theta)-\mathcal{L}(\bm v^\star)$ the excess training loss. By the orthogonality of conditional expectation, $\Delta=\int_0^1q(\sigma)e(\sigma)\,\mathrm{d}\sigma$. The following theorem characterizes how the effective supervision constrains velocity estimation at different noise levels.
\begin{theorem}[Interior versus terminal error control]
\label{thm:terminal_risk}
Suppose $e$ is $K$-Lipschitz on $[0,1]$, with $K>0$. Let $r_0=e(s_0)/K$ and $r_1=e(1)/K\leq1$. Assume $[s_0-r_0,s_0+r_0]\subseteq[0,1]$, $q(\sigma)\geq q_0>0$ on this interval, and $q(\sigma)\geq\underline\kappa(1-\sigma)$ on $[1-r_1,1]$. Then
\begin{equation}
\label{eq:terminal_error_bounds}
e(s_0)\leq\sqrt{K\Delta/q_0},\qquad e(1)\leq(6K^2\Delta/\underline\kappa)^{1/3}.
\end{equation}
\end{theorem}
 Theorem~\ref{thm:terminal_risk} gives $\mathcal{O}(\Delta^{1/2})$ and $\mathcal{O}(\Delta^{1/3})$ worst-case error-control rates at the interior and terminal levels under their stated assumptions. Since the bounds involve different constants, they do not order the actual errors. With the zero-measure property of $\sigma=1$, they indicate that the training objective constrains the terminal query least. Empirically, the degradation is confined to the exact endpoint (\S\ref{sec:diag}). The proof and tightness analysis are left in the \textbf{Appendix \S B.3}.

\paragraph{Terminal source erasure.} Beyond supervision decay, the terminal endpoint presents a second, independent limitation. At $s=1$, the interpolated state reduces to $\bm x_1=\bm\epsilon$, which is independent of the target action conditional on $c$. Let $\bm m^\star(\bm x,s,c)=\bm x-s\bm v^\star(\bm x,s,c)$ denote the ideal one-step estimator. We obtain the following result.
\begin{proposition}[Terminal source erasure]
\label{prop:source_erasure}
For any $\bm x$ and $c$, the ideal terminal velocity and one-step prediction satisfy
\begin{equation}
\label{eq:source_erasure}
\bm v^\star(\bm x,1,c)=\bm x-\mathbb{E}[\bm a\mid c],\quad \bm m^\star(\bm x,1,c)=\mathbb{E}[\bm a\mid c].
\end{equation}
\end{proposition}
As shown in Proposition~\ref{prop:source_erasure}, the ideal terminal prediction is independent of its initial source. Although the learned velocity field may exhibit source dependence due to approximation errors, such dependence is not prescribed by the ideal flow. The complete proof is given in the \textbf{Appendix \S B.4}. Such terminal singularity motivates shifting one-step prediction from the terminal endpoint to interior noise levels.

\subsection{\textbf{$\sigma$-Shift}}
\label{sec:sigma_shift}

Building upon above analysis, we present $\sigma$-Shift, a training-free framework that shifts one-step action generation from the terminal endpoint to \textbf{\textit{interior}} noise levels. In Fig.~\ref{fig:method}, our $\sigma$-Shift combines \textit{interior initialization} (\S\ref{sec:interior_initialization}), an action-structured history prior (\S\ref{sec:action_prior}), and reliability-aware selection (\S\ref{sec:adaptive_prediction}) between two interior one-step predictions.

\subsubsection{Interior One-Step Initialization}
\label{sec:interior_initialization}

The preceding analysis (\S\ref{sec:terminal_analysis}) motivates one-step prediction from an interior noise level rather than the terminal endpoint. However, at the beginning of an episode, executed action history may be insufficient to construct an informative flow source. In this case, we initialize one-step prediction from a scaled Gaussian state at an interior level $s_0\in(0,1)$, \ie, $\widehat{\bm a}=\bm m_\theta(s_0\bm\epsilon,s_0,c)$ with $\bm\epsilon\sim\mathcal{N}(\bm 0,\bm I_d)$.
This requires only one evaluation of the frozen action expert, without relying on an action prior. Once sufficient history becomes available, we instead adopt the action-structured source described next.

\subsubsection{Action-Structured Prior Construction}
\label{sec:action_prior}

Previous studies have demonstrated the potential of exploiting historical actions to construct informative flow sources for efficient robotic control~\cite{jia2026a2a,bai2026flash,zuo2026deltaflow}. Building on this insight, we leverage the temporal continuity of executed commands to provide a source for interior one-step generation. Nevertheless, directly reusing executed commands may introduce \textit{temporal lag} in arm motion and a \textit{no-transition bias} in gripper control. To decouple these distinct behaviors, we construct an action-structured prior by arm motion extrapolation and an equal-likelihood gripper center.

\paragraph{Arm motion extrapolation.} Let $\bm h=(\bm h_1,\ldots,\bm h_H)$ denote the most recent $H$ executed commands, normalized consistently with the predicted action chunk. Directly reusing historical commands may introduce temporal lag, as the robot continues moving during execution. To lighten this temporal offset, we extrapolate the recent arm motion to construct a prior for the upcoming action chunk:
\begingroup
\setlength{\abovedisplayskip}{4pt}
\setlength{\belowdisplayskip}{4pt}
\setlength{\abovedisplayshortskip}{4pt}
\setlength{\belowdisplayshortskip}{4pt}
\begin{equation}
\label{eq:arm_prior}
\bm p_t^{\mathrm{arm}}
=\bm h_H^{\mathrm{arm}}
+\frac{t}{\ell}
\bigl(\bm h_H^{\mathrm{arm}}-\bm h_{H-\ell}^{\mathrm{arm}}\bigr),
\quad t=1,\ldots,H.
\end{equation}
\endgroup
Here $\ell$ specifies the temporal interval for estimating the motion trend, and $t$ indexes future action steps. As displayed in Fig.~\ref{fig:method}b, the resulting prior $\bm p^{\mathrm{arm}}$ extends the recent motion trend beyond the latest executed command.

\paragraph{Equal-likelihood gripper center.} Unlike continuous arm motion, gripper commands exhibit prolonged holding states and discrete opening or closing transitions. Reusing the latest command may therefore introduce a bias towards state persistence. To address this issue, we construct an \textit{equal-likelihood gripper center} for a gripper whose latest command is at an endpoint $e$. It is equidistant from $H+1$ candidates that either hold $e$ or switch to the opposite endpoint $\bar e$ after step $\tau$ over $R$ commands:
\begingroup
\setlength{\abovedisplayskip}{4pt}
\setlength{\belowdisplayskip}{4pt}
\setlength{\abovedisplayshortskip}{4pt}
\setlength{\belowdisplayshortskip}{4pt}
\begin{equation}
\label{eq:gripper_center}
\begin{aligned}
g^{(\tau)}_t &= e+(\bar e-e)\,\mathrm{clip}\big(\tfrac{t-\tau}{R},0,1\big),\\
\|\bm g^\star-\bm g^{(\tau)}\|_2 &= \|\bm g^\star-\bm g^{(H)}\|_2,\quad \tau<H,
\end{aligned}
\end{equation}
\endgroup
where $t=1,\ldots,H$, $\tau\in\{0,\ldots,H\}$, and $\bm g^{(H)}$ holds $e$; $\bm g^\star$ is thus the unique circumcenter of the $H+1$ candidates. Under isotropic Gaussian corruption, these candidates have identical likelihoods at $\bm g^\star$, avoiding an explicit preference for state persistence or for any particular transition time during initialization. A gripper in transition instead keeps its latest command $h_H^{\mathrm{grip}}\bm 1_H$ as the prior. Further details are provided in Appendix~\S C.

\paragraph{Noise-masked source initialization.} Given the arm prior $\bm p^{\mathrm{arm}}$ and gripper center $\bm g^\star$, we construct an interior flow source through noise-masked interpolation, following the affine path of Gaussian flow matching~\cite{lipman2023flow,liu2023rectified}:
\begingroup
\setlength{\abovedisplayskip}{4pt}
\setlength{\belowdisplayskip}{4pt}
\setlength{\abovedisplayshortskip}{4pt}
\setlength{\belowdisplayshortskip}{4pt}
\begin{equation}
\label{eq:prior_source}
\bm x_s=(1-s)[\bm p^{\mathrm{arm}},\bm g^\star]+s[\bm\epsilon^{\mathrm{arm}},\bm 0],\quad s\in(0,1).
\end{equation}
\endgroup
Here, $[\cdot,\cdot]$ denotes concatenation along the action dimension. Gaussian noise is retained for the arm but masked for the gripper, preserving the equal-likelihood center (a gripper in transition is noised like the arm). The resulting source allows the frozen action expert to refine the history-informed initialization using current visual observations.

\begin{table*}[t]
\centering
\caption{\textbf{Main results on RoboTwin~2.0.} SR (\%) under Clean and Randomized settings; Avg. denotes their mean. NFE denotes sequential action-expert evaluations and all one-step methods use NFE=1. The official Gaussian NFE is reported in FastWAM/ImageWAM/LingBot-VA order. $^\dagger$ denotes results reproduced using the official implementation. For published methods that we do not reproduce, latency is not reported because their measurements were obtained on different hardware. --: unavailable.}
\label{tab:main}
\vspace{-0.5em}
\resizebox{\textwidth}{!}{
\setlength\tabcolsep{5pt}
\begin{tabular}{|lcc||cccc|cccc|cccc|}
\hline
\rowcolor{mygray}
& & & \multicolumn{4}{c|}{FastWAM~\cite{yuan2026fastwam}} & \multicolumn{4}{c|}{ImageWAM~\cite{zhang2026imagewam}} & \multicolumn{4}{c|}{LingBot-VA~\cite{li2026causal}} \\
\rowcolor{mygray}
Method & Training & NFE & Clean & Rand. & Avg. & ms$\downarrow$ & Clean & Rand. & Avg. & ms$\downarrow$ & Clean & Rand. & Avg. & ms$\downarrow$ \\
\hline
\hline
Gaussian, official & - & 10/10/50 & 91.8 & 90.2 & 91.0 & 563 & 93.8 & 92.9 & 93.4 & 463 & 91.9 & 91.6 & 91.8 & 6201 \\
\hline
DMD2~\cite{yin2024dmd} & $\checkmark$ & 1 & 82.5 & 83.4 & 82.9 & -- & 64.5 & 65.4 & 65.0 & -- & 52.7 & 48.5 & 50.6 & -- \\
SnapFlow~\cite{luan2026snapflow} & $\checkmark$ & 1 & 90.5 & 87.0 & 88.7 & -- & 88.0 & 88.2 & 88.1 & -- & -- & -- & -- & -- \\
Flash-WAM~\cite{akbari2026flashwam} & $\checkmark$ & 1 & 90.4 & 89.8 & 90.1 & -- & 91.6 & 91.0 & 91.3 & -- & 82.6 & 80.3 & 81.4 & -- \\
1Step-WAM~\cite{su2026onestepwam} & $\checkmark$ & 1 & 91.1 & 90.7 & 90.9 & -- & 92.3 & 92.6 & 92.4 & -- & -- & -- & -- & -- \\
RealtimeWAM~\cite{lv2026realtimewam} & $\checkmark$ & 1 & 92.0 & 89.7 & 90.8 & -- & -- & -- & -- & -- & -- & -- & -- & -- \\
\hline
\hline
Gaussian, 1 step & $\times$ & 1 & 70.1 & 68.9 & 69.5 & \textbf{118} & 50.5 & 36.0 & 43.3 & \textbf{242} & 80.0 & 72.9 & 76.5 & \textbf{2524} \\
\dflow-1$^\dagger$~\cite{zuo2026deltaflow} & $\times$ & 1 & 77.8 & 79.7 & 78.8 & 123 & 70.6 & 77.0 & 73.8 & 258 & 84.8 & 77.7 & 81.3 & 2552 \\
\rowcolor{mygray}
\textbf{\method{} (ours)} & $\times$ & 1 & \textbf{91.1} & \textbf{90.2} & \textbf{90.7} & 124 & \textbf{92.8} & \textbf{91.6} & \textbf{92.2} & 259 & \textbf{90.4} & \textbf{89.0} & \textbf{89.7} & 2557 \\
\hline
\end{tabular}
}
\vspace{-0.5em}
\end{table*}

\subsubsection{Reliability-Aware One-Step Prediction}
\label{sec:adaptive_prediction}

Although the action-structured prior offers informative guidance, its reliability may vary across execution steps. Moreover, inaccurate historical actions may bias one-step predictions because the interior initialization preserves source dependence. Therefore, we dynamically adjust the starting noise level based on prior reliability (\cf~Fig.~\ref{fig:method}).

\paragraph{Prior mismatch.} For the unknown future arm trajectory $\bm a^{\mathrm{arm}}$, the source in Eq.~\eqref{eq:prior_source} can be expressed as the training interpolation of $\bm a^{\mathrm{arm}}$ with the effective noise $\bm\xi_s=\bm\epsilon^{\mathrm{arm}}+\tfrac{1-s}{s}(\bm p^{\mathrm{arm}}-\bm a^{\mathrm{arm}})$, whose prior-induced shift is
\begingroup
\setlength{\abovedisplayskip}{4pt}
\setlength{\belowdisplayskip}{4pt}
\setlength{\abovedisplayshortskip}{4pt}
\setlength{\belowdisplayshortskip}{4pt}
\begin{equation}
\label{eq:noise_masking}
z_s = \frac{1-s}{s}\operatorname{rms}(\bm p^{\mathrm{arm}}-\bm a^{\mathrm{arm}}).
\end{equation}
\endgroup
Here, $\operatorname{rms}(\bm r)=\|\bm r\|_2/\sqrt{n}$ for $\bm r\in\mathbb{R}^n$, and $z_s$ measures the prior-induced deviation relative to the noise scale. As $s$ decreases, the influence of historical actions increases, but so does the effect of prior mismatch. In contrast, a larger $s$ attenuates this mismatch at the expense of weaker prior guidance. Thus, the preferable noise level depends on the unknown accuracy of the historical prior.

\paragraph{Adaptive two-level prediction.} To accommodate this uncertainty, we evaluate the constructed source at two interior noise levels $0<s_{\mathrm{lo}}<s_{\mathrm{hi}}<1$. 
 The two candidates $\bm m_j=\bm m_\theta(\bm x_{s_j},s_j,c)$, $j\in\{\mathrm{lo},\mathrm{hi}\}$, share the same Gaussian noise and visual conditioning and are computed in one batched evaluation of the frozen action expert. The $\bm m_{\mathrm{lo}}$ relies more on the prior, whereas $\bm m_{\mathrm{hi}}$ is less prior-dependent. To select between them, we approximate $z_{s_{\mathrm{lo}}}$ in Eq.~\eqref{eq:noise_masking}  by the score $\widehat z=(1-s_{\mathrm{lo}})/s_{\mathrm{lo}}\cdot\operatorname{rms}(\bm p^{\mathrm{ref}}-\bm m_{\mathrm{hi}})$, replacing the unknown action with $\bm m_{\mathrm{hi}}$ and the arm prior with the history reference $\bm p^{\mathrm{ref}}=[\bm p^{\mathrm{arm}},h_H^{\mathrm{grip}}\bm 1_H]$, whose held gripper command makes $\widehat z$ sensitive to predicted transitions. The final action chunk is $\bm m_{\mathrm{lo}}$ if $\widehat z\leq z_c$ and $\bm m_{\mathrm{hi}}$ otherwise. Because $\bm m_{\mathrm{hi}}$ can still retain some prior dependence, $\widehat z$ is a practical selection score rather than an unbiased estimator of the true mismatch.  The factor $(1-s_{\mathrm{lo}})/s_{\mathrm{lo}}$, which equals one at $s_{\mathrm{lo}}=0.5$, expresses $\widehat z$ in units of the injected noise, so $z_c=0.5$ means a prior-induced shift of half the noise scale. Pseudo-code is given in Appendix~\S D.

 \vspace{-0.5em}

\begin{table*}[t]
\centering
\caption{\textbf{Main results on LIBERO-Plus~\cite{fei2025liberoplus}.} SR (\%) of ImageWAM~\cite{zhang2026imagewam} across seven perturbation dimensions on a fixed 10\% subset of the benchmark (1{,}005 perturbed task instances). All methods are evaluated on the same task instances. NFE denotes sequential action-expert evaluations, and all one-step methods use NFE=1.}
\label{tab:liberoplus}
\vspace{-0.5em}
\resizebox{\linewidth}{!}{
\setlength\tabcolsep{9pt}
\begin{tabular}{|l||c|ccccccc|c|}
\hline
\rowcolor{mygray} 
Action source & NFE & Camera & Robot & Language & Light & Background & Noise & Layout & Total \\
\hline
\hline
Gaussian, 10 steps (official) & 10 & 77.3 & \textbf{53.6} & 90.1 & 94.6 & 84.5 & 93.0 & 78.2 & 82.1 \\
Gaussian, 1 step & 1 & 73.4 & 48.8 & 90.8 & 96.4 & 83.8 & 94.2 & 80.3 & 81.6 \\
$\Delta$-Flow-1 (training-free)~\cite{zuo2026deltaflow} & 1 & \textbf{79.2} & 49.6 & \textbf{91.4} & \textbf{98.2} & 84.5 & 95.9 & 76.8 & 82.8 \\
\rowcolor{mygray}
\textbf{\method{} (ours)} & 1 & \textbf{79.2} & 50.4 & \textbf{91.4} & \textbf{98.2} & \textbf{85.1} & \textbf{96.5} & \textbf{83.8} & \textbf{84.1} \\
\hline
\end{tabular}
}
\vspace{-8pt}
\end{table*}

\section{Experiments}
\label{sec:exp}
\label{sec:setup}

\paragraph{Setup.} We evaluate our $\sigma$-Shift in simulated and real-world manipulation settings. For \textbf{\textit{simulation scenarios}}, we focus on two benchmarks, \ie, RoboTwin 2.0~\cite{chen2025robotwin2} and LIBERO-Plus~\cite{fei2025liberoplus}.
\textbf{RoboTwin 2.0} is a bimanual manipulation benchmark comprising 50 tasks with two evaluation settings: \emph{Clean} maintains fixed initial configurations, and \emph{Randomized} perturbs object poses, lighting, and scene layouts. We conduct experiments with 100 trials per task. \textbf{LIBERO-Plus} evaluates the robustness of robotic policies across seven perturbation dimensions, including camera viewpoints, robot configurations, \etc. For \textbf{\textit{real-world manipulation}},  we deploy $\sigma$-Shift on a single-arm Franka Research 3 (FR3) robot and test three precise operation tasks with 20 trials per task: \textit{USB insertion}, \textit{charger plugging}, and \textit{DDR3 installation}.  We report the success rate (SR) as the evaluation metric. All tasks use the same pretrained models and inference settings.

\vspace{-0.5em}

\paragraph{Implementation Details.} Details are left in Appendix~\S A.

\subsection{Quantitative Comparison}
\label{sec:main}

\para{Settings.}
We evaluate \method on three pretrained WAMs: FastWAM~\cite{yuan2026fastwam}, ImageWAM~\cite{zhang2026imagewam}, and LingBot-VA~\cite{li2026causal}. For each model, we use the official pretrained checkpoint and keep all model parameters frozen, requiring no extra training. We compare \method with two counterparts of one-step baselines. \textit{Training-based methods} include DMD2~\cite{yin2024dmd}, SnapFlow~\cite{luan2026snapflow}, Flash-WAM~\cite{akbari2026flashwam}, 1Step-WAM~\cite{su2026onestepwam}, and RealtimeWAM~\cite{lv2026realtimewam}. \textit{Training-free methods} include Gaussian one-step sampling (Gaussian-1) and \dflow-1~\cite{zuo2026deltaflow}. 

\para{RoboTwin 2.0.}
Tab.~\ref{tab:main} shows that \method obtains average SRs of 90.7\%, 92.2\%, and 89.7\% on FastWAM~\cite{yuan2026fastwam}, ImageWAM~\cite{zhang2026imagewam}, and LingBot-VA~\cite{li2026causal}, respectively. Compared with \dflow-1~\cite{zuo2026deltaflow}, it improves the Clean/Randomized SRs by 13.3/10.5 points on FastWAM, 22.2/14.6 points on ImageWAM, and 5.6/11.3 points on LingBot-VA, demonstrating consistent gains across all three WAMs and both evaluation settings. Despite using only one action-expert evaluation, \method remains within 0.3, 1.2, and 2.1 points of the corresponding official multi-step samplers. Meanwhile, it reduces policy-call latency, yielding 4.5$\times$/1.8$\times$/2.4$\times$ speedups, respectively. These results show that \method retains near-multi-step performance while consistently reducing inference cost across various WAM architectures.

\para{LIBERO-Plus.}
Our \method obtains 84.1\% SR, compared with 82.1\% for Gaussian-10 and 82.8\% for \dflow-1 (\cf~Tab.~\ref{tab:liberoplus}). We adopt LIBERO-Plus because the standard LIBERO suites are saturated for this model: Gaussian-1 at times even exceeds the official multi-step sampler~\cite{zuo2026deltaflow}. Even on this subset, Gaussian-1 stays close to Gaussian-10 (81.6\% vs.\ 82.1\%), so these differences (about one standard error on 1{,}005 instances) mainly show that \method preserves multi-step performance across the seven perturbation types, rather than establishing a ranking.

\begin{table}[t]
\centering
\caption{\textbf{Real-world precise manipulation results.} Successful trials (out of 20) on three manipulation tasks with LingBot-VA~\cite{li2026causal}.}
\label{tab:real_robot}
\vspace{-0.5em}
\resizebox{\linewidth}{!}{
\setlength\tabcolsep{4pt}
\begin{tabular}{|l|c||cccc|}
\hline
\rowcolor{mygray}
Method & NFE & USB & Charger & DDR3 & Avg. SR (\%) \\
\hline
\hline
Gaussian, 10 steps & 10 & 13 & 20 & 7 & 66.7 \\
Gaussian, 1 step & 1 & 0 & 2 & 0 & 3.3 \\
\dflow-1~\cite{zuo2026deltaflow} & 1 & 7 & 14 & 0 & 35.0 \\
\rowcolor{mygray}
\textbf{\method{} (ours)} & 1 & \textbf{11} & \textbf{20} & \textbf{6} & \textbf{61.7} \\
\hline
\end{tabular}
}
\vspace{-0.5em}
\end{table}

\para{Real-world manipulation.}
As shown in Tab.~\ref{tab:real_robot} on three precision-sensitive FR3 tasks, \method achieves a 61.7\% average SR (37/60 trials), surpassing Gaussian-1 and \dflow-1~\cite{zuo2026deltaflow} by 58.4 and 26.7 points. It matches the official 10-step sampler on charger plugging (20/20) and trails its avg. SR by only 5.0 points, while requiring just one action-expert evaluation instead of ten. These results validate our structured interior initialization for fine-grained real-world control.

\subsection{Diagnostic Experiments}
\label{sec:diag}

\begin{table}[t]
\centering
\caption{\textbf{Component ablation.} SR (\%) on the same final RoboTwin evaluation scenes using FastWAM; Avg. denotes the mean of Clean and Randomized settings. \textbf{II}: Interior Initialization; \textbf{ASP}: Action-Structured Prior; \textbf{RAP}: Reliability-Aware Prediction.}
\label{tab:component_ablation}
\vspace{-0.5em}
\resizebox{\linewidth}{!}{
\setlength\tabcolsep{12pt}
\begin{tabular}{|ccc||ccc|}
\hline
\rowcolor{mygray}
\multicolumn{3}{|c||}{Components} & \multicolumn{3}{c|}{SR (\%)} \\
\rowcolor{mygray}
II & ASP & RAP & Clean & Random & Avg. \\
\hline
\hline
$\times$ & $\times$ & $\times$ & 70.1 & 68.9 & 69.5 \\
$\checkmark$ & $\times$ & $\times$ & 90.6 & 89.0 & 89.8 \\
$\checkmark$ & $\checkmark$ & $\times$ & \textbf{91.2} & 89.3 & 90.3 \\
$\checkmark$ & $\times$ & $\checkmark$ & 90.4 & 89.9 & 90.2 \\
$\checkmark$ & $\checkmark$ & $\checkmark$ & 91.1 & \textbf{90.2} & \textbf{90.7} \\
\hline
\end{tabular}
}
\vspace{-1.0em}
\end{table}

\begin{figure}[!t]
    \centering
    \includegraphics[width=\linewidth]{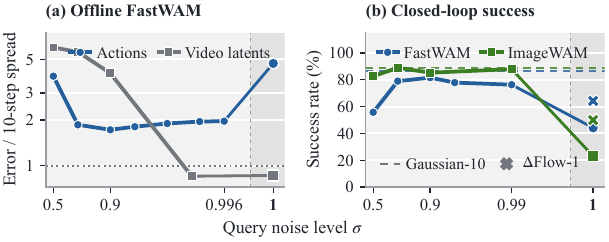}
    \vspace{-2.0em}
    \caption{\textbf{One-step action prediction degrades at $\sigma$=1.} \textbf{a)}~Offline one-step error of FastWAM, normalized by the spread of two 10-step samples. \textbf{b)}~Closed-loop success of no-prior one-step queries.} 
    \label{fig:sigma}
    \vspace{-0.5em}
\end{figure}
To verify the efficacy of $\sigma$-Shift and each module, we performed extensive diagnostic experiments.

\noindent\textbf{Key Component Analysis.}
\label{sec:exp_component}
Contributions of Interior Initialization (II), the Action-Structured Prior (ASP), and Reliability-Aware Prediction (RAP) were evaluated in Tab.~\ref{tab:component_ablation}. The first row refers to Gaussian (1-Step) baseline. Four crucial conclusions can be drawn. \textbf{First,} by simply applying II without any action prior, the model achieves \textbf{89.8\%} SR, demonstrating that avoiding the terminal endpoint already provides an effective initialization for one-step prediction. \textbf{Second,} with the guidance of ASP, the model constructs a history-informed source from executed actions, improving the Clean/Randomized SRs from 90.6\%/89.0\% to \textbf{91.2\%/89.3\%}, indicating that action history offers effective guidance once the query lies inside the flow. \textbf{Third,} adding RAP raises the Randomized SR from 89.3\% to 90.2\% while maintaining comparable performance on Clean scenes (91.1\% vs.\ 91.2\%). \textbf{Finally,} II increases the average SR from 69.5\% to 89.8\%, narrowing the gap to the official multi-step sampler from 21.5 to only 1.2\%. This identifies II, which directly avoids the terminal endpoint, as the primary source of improvement (\ie, our core contribution). ASP and RAP then address the extra challenges of source construction and prior mismatch on top of this strong interior baseline. Overall, they get 90.7\% average SR and matches the multi-step sampler at 90.2\% under Randomized scenes.

\begin{figure*}[t]
    \centering
    \includegraphics[width=0.93\linewidth]{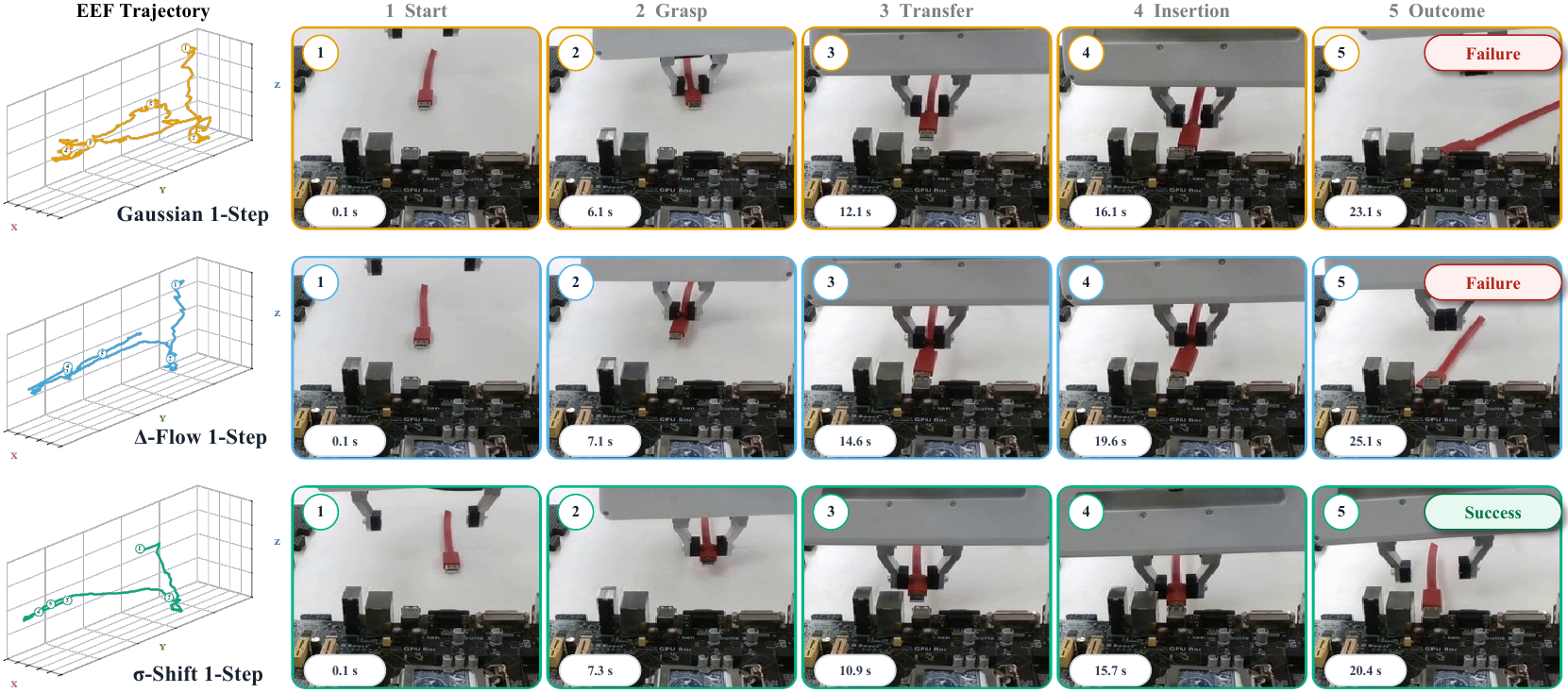}
    \vspace{-0.5em}
    \caption{\textbf{Qualitative comparison on real-world USB insertion.} Each row shows the end-effector (EEF) trajectory and five execution stages for Gaussian-1, \dflow-1, and \method with LingBot-VA~\cite{li2026causal}.}
    \label{fig:real_robot}
    \vspace{-0.8em}
\end{figure*}

\para{Endpoint diagnostic.} Fig.~\ref{fig:sigma} queries the frozen models from the no-prior source $\bm x=\sigma\bm\epsilon$. Panel~(a) reports median one-step error over 759 offline FastWAM calls, normalized by the spread of two 10-step samples (for video latents, values below 1 reflect predictions near the posterior mean); panel~(b) reports closed-loop success on a subset of RoboTwin tasks with 10 scenes each. From $\sigma=0.75$ to $0.996$, the action error stays within 1.7--2.0 but jumps to 4.71 at $\sigma=1$, where success also collapses. Because both WAMs receive the timestep in bf16, $0.992$ and $0.996$ are the last distinct levels below 1, so the degradation is confined to the exact endpoint. Replacing only the timestep with 996, or only the input with $0.996\bm\epsilon$, lowers the endpoint error to 2.30 and 3.68 (Tab.~9), consistent with the zero-measure argument in \S\ref{sec:terminal_analysis}. The video branch, which inherits a pretrained Wan backbone, shows no such defect (0.85 vs.\ 0.86 at $\sigma=0.99$ and $1$), suggesting that the action expert, trained only on robot data, lacks a prior at this unconstrained level. The rise at $\sigma=0.5$ is expected, since $\sigma\bm\epsilon$ omits the $(1-\sigma)\bm a$ component; low levels thus need an informative prior, which ASP provides.

\begin{table}[t]
\centering
\caption{\textbf{Ablation of action-structured prior.} SR (\%) on RoboTwin using FastWAM. \textbf{AME}: Arm Motion Extrapolation; \textbf{EGC}: Equal-Likelihood Gripper Center.}
\label{tab:ablation_asp}
\vspace{-0.5em}
\resizebox{\linewidth}{!}{
\setlength\tabcolsep{14pt}
\begin{tabular}{|cc||ccc|}
\hline
\rowcolor{mygray}

AME & EGC & Clean & Random & Avg. \\
\hline
\hline
$\times$ & $\times$ & 90.4 & 89.9 & 90.2 \\
$\checkmark$ & $\times$ & 90.7 & 90.1 & 90.4 \\
$\times$ & $\checkmark$ & 90.9 & 90.1 & 90.5 \\
\rowcolor{mygray}
$\checkmark$ & $\checkmark$ & \textbf{91.1} & \textbf{90.2} & \textbf{90.7} \\
\hline
\end{tabular}
}
\vspace{-0.5em}
\end{table}

\para{Action-structured prior.}
We evaluate the efficacy of arm motion extrapolation (AME) and the equal-likelihood gripper center (EGC) in Tab.~\ref{tab:ablation_asp}. From this analysis, three key conclusions can be drawn. \textbf{First,} introducing AME improves the average SR from 90.2\% to 90.4\%, consistent with the view that extrapolating recent arm motion alleviates the temporal lag of reused commands. \textbf{Second,} EGC yields a larger average gain of 0.3 points (from 90.2\% to 90.5\%), suggesting that equalizing holding and transition hypotheses reduces the no-transition bias of gripper history. \textbf{Finally,} combining AME and EGC achieves the best Clean, Randomized, and average SRs of 91.1\%, 90.2\%, and 90.7\%, respectively. This suggests that the two components provide complementary priors for arm motion and gripper transitions.

\begin{table}[t]
\centering
\caption{\textbf{Ablation of reliability-aware prediction.} SR (\%) on RoboTwin using FastWAM. All variants use the same action-structured prior and startup level $\sigma_0=0.9$.}
\label{tab:ablation_rap}
\vspace{-0.5em}
\resizebox{\linewidth}{!}{
\setlength\tabcolsep{7pt}
\begin{tabular}{|l|c||ccc|}
\hline
\rowcolor{mygray}
Selection & Query level $s$ & Clean & Random & Avg. \\
\hline
\hline
Fixed low & 0.5 & 90.8 & 89.8 & 90.3 \\
Fixed high & 0.75 & 90.9 & 89.1 & 90.0 \\
Fixed & 0.6 & 91.2 & 89.3 & 90.3 \\
Mean prediction & $\{0.5,0.75\}$ & 91.0 & 89.3 & 90.2 \\
\rowcolor{mygray}
\textbf{Adaptive (ours)} & $\{0.5,0.75\}$ & 91.1 & \textbf{90.2} & \textbf{90.7} \\
\hline
\end{tabular}
}
\vspace{-0.8em}
\end{table}

\para{Reliability-aware prediction.}
Tab.~\ref{tab:ablation_rap} compares RAP with fixed-level queries and prediction averaging. \textbf{First,} fixed queries exhibit a mild trade-off: $s=0.6$ performs best on Clean scenes (91.2\%), whereas $s=0.5$ performs best on Randomized scenes (89.8\%). \textbf{Second,} averaging the two predictions provides no additional benefit, achieving 90.2\% average SR. \textbf{Finally,} RAP maintains 91.1\% SR on Clean scenes while improving the Randomized SR to 90.2\%, yielding the best average SR of 90.7\%. This exceeds the best fixed query by 0.4 points and prediction averaging by 0.5 points. With a single threshold $z_c=0.5$, RAP switches to the higher-noise candidate in 23.4\% of FastWAM calls but in only 0.4\% of ImageWAM calls on Clean scenes, where the prior is almost always reliable; it thus adapts to each model without per-model tuning (Appendix~\S E).

\subsection{Qualitative Comparison}
\label{sec:vis}

\para{Real-world manipulation.} Fig.~\ref{fig:real_robot} compares USB-insertion rollouts of the three one-step methods. Though all methods grasp and transfer the connector, Gaussian-1 and \dflow-1 fail during the final alignment and insertion stages, ending at 23.1 and 25.1 seconds, respectively. In contrast, \method completes the insertion in 20.4 seconds. This comparison shows its advantage in preserving action consistency by the precise alignment and contact-rich interaction required for insertion. More qualitative results are left in Appendix~F.

\section{Conclusion}

In this paper, we identified \emph{Terminal Singularity} in one-step generation: supervision vanishes toward the full-noise endpoint in evaluated WAMs, while the ideal Gaussian mapping erases dependence on its initial source. Accordingly, we proposed $\sigma$-Shift, a training-free framework shifting one-step prediction to interior noise levels. Through interior initialization, action-structured prior, and reliability-aware prediction, $\sigma$-Shift preserves source information, mitigates temporal lag and no-transition bias in historical actions, and adaptively controls prior effect without extra retraining. Extensive experiments on simulated and real-world manipulation show that $\sigma$-Shift consistently outperforms training-free one-step baselines. We hope this work encourages further exploration of flow initialization for efficient WAMs.

\section*{LLM Usage Statement}
\label{sec:llm_usage}
\noindent\textbf{LLM-assisted research and writing.}
ChatGPT (OpenAI) was used to assist with language polishing and grammatical refinement of the manuscript, as well as the generation and refinement of portions of the experimental code. All AI-assisted code was reviewed and tested by the authors. The authors take full responsibility for the technical content and experimental results.

{
    \small
    \bibliographystyle{ieeenat_fullname}
    \bibliography{main}
}

\end{document}